\documentclass[preprint,12pt,nopreprintline]{elsarticle}

\usepackage[T1]{fontenc}
\usepackage{lmodern}
\usepackage{graphicx}
\usepackage{amsmath}
\usepackage{amssymb}
\usepackage{booktabs}
\usepackage{array}
\usepackage{algorithm}
\usepackage{algpseudocode}
\usepackage[margin=1in]{geometry}
\usepackage[hyphens]{url}
\usepackage[hidelinks]{hyperref}
\hypersetup{pdfauthor={Muhammad Mohsin Khadim, Salman Liaquat, Abeer Nasir Chaudhry}, pdftitle={TokenDSP: Training-Free Prompt Compression via Spectral Residual and Information-Theoretic Analysis of Token Embeddings}}
\biboptions{sort&compress}

\begin{document}

\begin{frontmatter}

\title{TokenDSP: Training-Free Prompt Compression via Spectral Residual and Information-Theoretic Analysis of Token Embeddings}

\author[nust]{Muhammad Mohsin Khadim}
\author[nust]{Salman Liaquat\corref{cor1}}
\ead{salmanliaquat@ieee.org}
\author[aus]{Abeer Nasir Chaudhry}

\cortext[cor1]{Corresponding author.}

\affiliation[nust]{organization={National University of Sciences and Technology (NUST)}, city={Islamabad}, country={Pakistan}}
\affiliation[aus]{organization={American University of Sharjah}, city={Sharjah}, country={United Arab Emirates}}

\begin{abstract}
Reducing the number of input tokens a large language model must process is necessary to control inference cost and latency. Leading selective compressors such as LLMLingua-2 rely on a supervised token classifier that costs hundreds of milliseconds and several gigabytes of resident memory at every compression call. We propose TokenDSP, a training-free alternative that treats the contextual-embedding trajectory of a small frozen encoder as a multi-channel discrete-time signal, and scores each word by a discrete-transform property of that signal. A short-time Fourier transform variant recovers locally important words. Linear predictive coding innovation and Gaussian-process conditional variance are evaluated as training-free alternatives. A small rule-based overlay protects digits, negations, and proper nouns. We evaluate end to end with gpt-4o-mini on 500 examples each from SQuAD, GSM8K, and HotpotQA, comparing all methods on a common kept-token axis rather than on each method's native ratio parameter. At matched 60 percent retention, TokenDSP is statistically indistinguishable from the supervised baseline on all three tasks, scoring 93.2 against 93.6 on SQuAD, 82.8 against 83.6 on GSM8K, and 64.0 against 65.2 on HotpotQA. It compresses roughly 15 times faster from an 87 MB encoder rather than a 2.1 GB classifier. At the tighter 40 percent budget it is 9.6 points more accurate on GSM8K and less accurate on the two factual tasks. Ablations across scorers, overlay states, and datasets, and a measurement of word-class selectivity, locate the source of this accuracy. At moderate retention, TokenDSP therefore matches supervised accuracy at a fraction of its compute cost.
\end{abstract}

\begin{keyword}
Prompt compression \sep Spectral residual \sep Training-free inference \sep
Large language models \sep Token selection \sep Short-time Fourier transform
\end{keyword}

\end{frontmatter}

\section{Introduction}
\label{sec:intro}
Large language model (LLM) deployment costs and inference latency scale approximately linearly with the number of input tokens~\cite{chen2023frugalgpt}. Reducing the length of an input prompt without altering its task-relevant content has therefore become a practical lever for serving systems. Prompt compression methods that select a subset of the input words at inference time have proliferated in the past two years~\cite{li2025promptcompressionsurvey} and are now standard infrastructure in retrieval-augmented and tool-augmented LLM stacks.

The rest of this section reviews prior work on prompt compression, token reduction in transformers, and spectral and information-theoretic scoring. It then identifies the research gap that motivates this study and states the contributions of the paper.

\subsection{Prompt Compression}
\label{sec:related}
Selective prompt compressors estimate token importance from a learned scoring oracle. Selective-Context~\cite{li2023selectivecontext} and LLMLingua~\cite{jiang2023llmlingua} rank tokens by self-in\-for\-ma\-tion under a small causal language model. LLMLingua-2~\cite{pan2024llmlingua2} replaces the probe with a token-classification head distilled from GPT-4 labels on meeting-transcript data. PartPrompt~\cite{mao2026partprompt} prunes a global parse tree whose node values come from per-sentence local entropy. Across these methods the scoring component is a multi-hundred-megabyte model that adds hundreds of milliseconds and several gigabytes of resident memory at every compression call. Its behaviour also inherits the distribution of the labelling probe or the training corpus.

Beyond these self-information and classifier-based compressors, a further wave of methods maps out the remaining design space. Perception Compressor~\cite{tang2025perception} is training-free but derives its retention scores from a language model's perception of the input. A language model therefore still runs at compression time. BEAVER~\cite{hu2026beaver} selects whole structural units, which presumes an input with exploitable document structure. COMI~\cite{tang2026comi} is query-conditioned and merges tokens within groups. The context-aware sentence encoder of Liskavets~et~al.~\cite{liskavets2025cpc} is also query-conditioned and operates on sentences rather than words. Kummer~et~al.~\cite{kummer2026promptcompressionwildmeasuring} show that the end-to-end benefit of LLMLingua-style compression depends on whether its preprocessing time is offset by faster decoding. Outside the operating window where prompt length, compression ratio, and hardware are well matched, the compression step cancels the gain. Soft-prompt methods~\cite{chang2024speechprompt,zheng2024blackbox} learn continuous prompt embeddings instead of shortening the input text.

\subsection{Token Reduction in Transformers}
Outside prompt compression, token reduction is well established in vision transformers, which prune, merge, or cluster tokens. ToMe~\cite{bolya2023tome} merges similar tokens by bipartite matching. Wang and Yang~\cite{wang2025ltm} learn per-block merge masks under an information-bottleneck objective. TCFormer~\cite{zeng2024tcformer} replaces the patch grid with density-based dynamic clusters. Zero-TPrune~\cite{wang2024zerotprune} ranks tokens through the attention graph of a pretrained model without retraining. These methods share a score, merge, and aggregate template.

\subsection{Spectral and Information-Theoretic Scoring}
Discrete transforms are increasingly placed inside deep networks as intermediate layers, for example to update low- and high-frequency feature bands separately in image super-resolution~\cite{zuo2024fdrnet}. The spectral-residual saliency of Hou and Zhang~\cite{hou2007saliency}, formulated for two-dimensional visual attention, has not been applied to the one-dimensional embedding trajectories that small text encoders produce. On the information-theoretic side, Gaussian-process regression~\cite{rasmussen2006gp} yields closed-form conditional variances. Krause and Guestrin~\cite{krause2005nearoptimal} select near-optimal observation subsets by exploiting submodularity, a line related to the determinantal point processes used for extractive summarisation~\cite{kulesza2012dpp}.

\subsection{Research Gap and Contributions}
\label{sec:gap}
Across the methods reviewed above, the importance of each token is obtained either from a learned model that runs at every compression call or from a query-conditioned ranking of whole sentences. Classical spectral and Gaussian-process tools, in turn, appear inside deep networks as layers or in sensor placement and summarisation, but not as the token-selection criterion itself. It has therefore not been tested whether a training-free, closed-form transform of a frozen encoder's embedding trajectory can match a supervised compressor when both keep the same number of tokens. It is also unknown what such a transform selects, and how much of its accuracy depends on simple protection rules.

This paper addresses that gap by examining what is lost when the learned scoring oracle is removed entirely and replaced with a closed-form transform of a frozen encoder's embedding trajectory. On three question-answering benchmarks at matched retention, the loss in downstream accuracy is close to none, while the compute saved is roughly an order of magnitude. The study addresses three questions. The first is how close a training-free spectral scorer comes to a supervised compressor when both keep the same number of tokens. The second is how much of that accuracy comes from the spectral transform itself rather than from a small set of protection rules. The third is what each training-free scorer costs to run relative to the supervised compressor.

The main contributions of this paper are as follows.
\begin{itemize}
\item A discrete-time-signal formulation of prompt compression, with spectral-residual scorers based on the fast Fourier transform (FFT) and the short-time Fourier transform (STFT). Two further scorers use linear predictive coding (LPC) innovation and mutual information (MI) via Gaussian-process conditional variance. All four run on a frozen encoder's embedding trajectory and need no probe model at compression time.
\item An end-to-end evaluation on factual question answering (QA), arithmetic word problems, and multi-hop QA at $n = 500$ each, on a common kept-token axis. It includes a $3 \times 2 \times 3$ ablation over scorers, overlay states, and datasets, and a $2 \times 2$ decomposition of scorer and overlay. A direct measurement shows that the transform alone ranks content words above function words at an area under the receiver operating characteristic curve (AUC) of $0.74$.
\item A cost analysis showing that TokenDSP reaches the accuracy of a supervised state-of-the-art compressor at matched retention, with roughly an order of magnitude lower compression latency and a much smaller model footprint.
\end{itemize}

The remainder of this paper is organised as follows. Section~\ref{sec:method} presents the proposed method, and Section~\ref{sec:setup} describes the experimental setup. Section~\ref{sec:results} reports and discusses the results, including the limitations of the study. Section~\ref{sec:conclusion} concludes the paper.

\section{Proposed Methodology}
\label{sec:method}

\begin{figure}[!t]
\centering
\includegraphics[width=\textwidth]{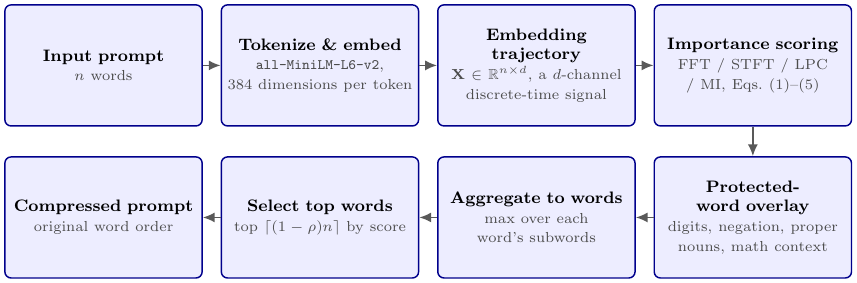}
\caption{Proposed TokenDSP compression pipeline. The $n$ input words are embedded as the trajectory $\mathbf{X}$ with $d$ channels, scored by one of four training-free scorers, adjusted by the protected-word overlay, and reduced to the top $\lceil(1-\rho)n\rceil$ words, where $\rho$ is the removal ratio. FFT: fast Fourier transform. STFT: short-time Fourier transform. LPC: linear predictive coding. MI: mutual information.}
\label{fig:pipeline}
\end{figure}

The proposed TokenDSP pipeline takes an input prompt and extracts per-word contextual embeddings with a small off-the-shelf transformer encoder. Each word then receives a scalar importance score derived from a spectral-residual analysis of the resulting embedding trajectory. A rule-based overlay hard-protects semantically irreducible tokens (digits, negations, proper nouns, math-context words). Subword scores are aggregated to the word level. The highest-scoring words then form the compressed prompt. The full data flow is summarised in Figure~\ref{fig:pipeline}. The entire pipeline is training-free, runs on a single central processing unit (CPU) core, and uses no gradient computation at inference time. TokenDSP is also query-agnostic. A single compression of a context can therefore serve any number of downstream questions. Unlike a query-conditioned method, it cannot discard content that the query does not touch.

\subsection{Problem Statement and Signal View}
\label{sec:method-signal}
Let $\mathbf{W} = (w_1, \ldots, w_n)$ be an input word sequence. Let $\rho \in (0,1)$ be a removal ratio denoting the fraction of words to be dropped. The retained subset $\mathcal{S} \subseteq \{1, \ldots, n\}$ then has size $\lceil (1 - \rho) n \rceil$. The task is to choose $\mathcal{S}$ such that the reconstructed prompt preserves the information the downstream LLM needs to answer a task query. We decompose the problem into per-word importance scoring followed by top-$k$ selection, and impose no supervision on the scorer. Throughout, we refer to $1-\rho$ as the \emph{retention}. Section~\ref{sec:setup-protocol} explains why every comparison is indexed by retention.

A small transformer encoder maps the words to contextual subword embeddings, which are aggregated to one vector $\mathbf{e}_i \in \mathbb{R}^d$ per word and stacked into the trajectory $\mathbf{X} \in \mathbb{R}^{n \times d}$. We interpret $\mathbf{X}$ as a $d$-channel discrete-time signal indexed by position. Adjacent contextual embeddings tend to vary smoothly because each attends over overlapping local context. Semantically distinctive words introduce abrupt transitions. Section~\ref{sec:results-selectivity} tests this premise directly.

\subsection{Spectral-Residual Scoring via FFT}
Let the discrete Fourier transform (DFT) of $\mathbf{X}$ along the sequence axis be $\mathbf{F} = \mathrm{DFT}(\mathbf{X}) \in \mathbb{C}^{K \times d}$, with $K = \lfloor n/2 \rfloor + 1$ non-negative-frequency bins. The Hermitian symmetry of the DFT of a real-valued input makes the remaining bins redundant~\cite{oppenheim2010dsp}. The operator is applied channel-wise. We construct a low-pass spectrum by retaining only the lowest $\lceil \alpha K \rceil$ bins, with $\alpha \in (0, 1]$,
\begin{equation}
\mathbf{F}'[k, :] =
\begin{cases}
\mathbf{F}[k, :], & k \le \lceil \alpha K \rceil \\
\mathbf{0}, & \text{otherwise}.
\end{cases}
\label{eq:lowpass}
\end{equation}
The smoothed trajectory is the inverse discrete Fourier transform (IDFT) of the low-pass spectrum, $\mathbf{X}_{\text{low}} = \mathrm{IDFT}(\mathbf{F}')$. The per-token importance score is the Euclidean magnitude of the residual at position $i$,
\begin{equation}
s_i = \bigl\lVert \mathbf{x}_i - \mathbf{x}_{\text{low},i} \bigr\rVert_2,
\label{eq:score}
\end{equation}
where $\mathbf{x}_i, \mathbf{x}_{\text{low},i} \in \mathbb{R}^d$ are the $i$th rows of $\mathbf{X}$ and $\mathbf{X}_{\text{low}}$ respectively. Here $\lVert \cdot \rVert_2$ denotes the Euclidean norm across the $d$ embedding channels. A large $s_i$ means the position-$i$ embedding carries content the low-frequency trend cannot predict. Such tokens are retained. Those well explained by the trend are removable. We use $\alpha = 0.3$ throughout. This value, and the two overlay boost factors in Section~\ref{sec:method-overlay}, were fixed a priori and never tuned per dataset or per retention level. No test-set selection is therefore folded into the reported numbers. We make no claim that they are optimal. A sensitivity analysis over $\alpha$ and the boosts is the most immediate piece of missing evidence about this pipeline. Equations~(\ref{eq:lowpass})--(\ref{eq:score}) mirror the spectral-residual saliency of Hou and Zhang~\cite{hou2007saliency}, originally formulated for 2D visual attention. Here it operates on a 1D embedding trajectory.

\subsection{Windowed Extension}
A global FFT can miss tokens that are locally important but sit inside a globally smooth region, for example transitional phrases or reasoning-chain connectives. We therefore evaluate an STFT variant. With window size $W$ and hop $H$, let $\mathcal{W}_j = \{jH, \ldots, jH + W - 1\}$ denote the $j$th analysis window. We apply (\ref{eq:lowpass})--(\ref{eq:score}) independently within each window, obtaining a per-window score $s_i^{(j)}$ for every $i \in \mathcal{W}_j$. The final score is
\begin{equation}
s_i^{\text{STFT}} = \max_{j\,:\,i \in \mathcal{W}_j} s_i^{(j)}.
\label{eq:stft}
\end{equation}
We use $W = 64$ and $H = 32$ (50\% overlap), again fixed a priori rather than selected on any evaluation set. Max-pooling across windows preserves local time-frequency structure that a single global FFT averages away.

\subsection{Alternative Scorers}
\label{sec:method-alt}
Beyond the Fourier scorers, two further training-free scorers operate on the same trajectory $\mathbf{X}$ and are compared in Section~\ref{sec:results}.

\subsubsection{Linear Predictive Coding Innovation}
By Wold's decomposition theorem~\cite{wold1938decomposition}, a covariance-stationary process splits into a deterministic component and an innovation process whose values at consecutive times are mutually uncorrelated. For each embedding channel $c$ we fit an autoregressive model of order $p$ by ridge-regularised least squares and take the one-step prediction residual $\varepsilon_{i, c} = x_{i, c} - \hat{x}_{i, c}$. The LPC score is the norm of the multi-channel innovation vector,
\begin{equation}
s_i^{\text{LPC}} = \bigl\lVert \boldsymbol{\varepsilon}_i \bigr\rVert_2,
\label{eq:lpc-score}
\end{equation}
with $p = 4$ throughout. Words that introduce a content shift not present in the recent past produce large innovations and are retained.

\subsubsection{Mutual Information via Gaussian-Process Conditional Variance}
Treating $\mathbf{X}$ as a sample path of a zero-mean Gaussian process with the cosine-similarity kernel $\mathbf{K}$, $K_{ij} = \mathbf{x}_i^\top \mathbf{x}_j / (\lVert \mathbf{x}_i \rVert\, \lVert \mathbf{x}_j \rVert)$, the posterior variance of position $i$ given all other positions is~\cite{rasmussen2006gp}
\begin{equation}
\mathrm{Var}(\mathbf{x}_i \mid \mathbf{x}_{-i}) \;=\; \frac{1}{[(\mathbf{K} + \tau \mathbf{I})^{-1}]_{ii}},
\label{eq:mi-score}
\end{equation}
where $\tau > 0$ is a small ridge term for numerical stability. Words that are difficult to predict from the rest of the sequence have high conditional variance and are retained. Under a Gaussian-process model, the mutual-information criterion of Guestrin, Krause and Singh~\cite{guestrin2005sensor} for near-optimal sensor placement reduces to the same ranking. Both scorers plug into the same overlay and aggregation pipeline as the FFT and STFT scorers.

\subsection{Protected-Word Overlay}
\label{sec:method-overlay}
Because spectral scoring alone cannot reliably isolate every semantically load-bearing word, we add a small rule-based protection layer that assigns $s_i = \infty$ to three kinds of word. These are (i) any word containing a digit, (ii) negation words (for example \emph{not}, \emph{never}, contractions such as \emph{don't}), and (iii) mid-sentence capitalised words as a cheap proper-noun proxy. When the text contains at least one digit we additionally protect (iv) math-context words (\emph{per}, \emph{total}, \emph{remainder}, and similar) within two positions of a digit, and (v) multi-word verbal math patterns (\emph{per day}, \emph{more than}, \emph{divided by}) detected by regular expression. Two multiplicative boosts refine the remaining scores. The first applies a factor of $1.5\times$ to sentence-initial words. The second applies a factor of $2\times$ to non-stopword words that either have unit passage frequency (a rarity proxy) or are adjacent ($\pm 2$ positions) to a digit. No rule requires training data. Section~\ref{sec:results-caps} measures the cost of rule (iii).

\subsection{Aggregation and Reconstruction}
\label{sec:method-agg}
After the overlay, per-subword scores are aggregated to the word level by taking the maximum score of each word's constituent subwords through the tokenizer offset mapping. Words are then sorted by score, the top $\lceil (1-\rho)n \rceil$ retained, and concatenated in original character order to form the compressed prompt. Algorithm~\ref{alg:tokendsp} summarises the pipeline. The embedding model is \texttt{all-MiniLM-L6-v2}~\cite{wang2020minilm,reimers2019sbert}, which produces 384-dimensional embeddings and occupies roughly $87$\,MB on disk, against $2.1$\,GB for the LLMLingua-2 classifier checkpoint.

\begin{algorithm}[!t]
\caption{TokenDSP compression}
\label{alg:tokendsp}
\begin{algorithmic}[1]
\Require Word sequence $\mathbf{W} = (w_1, \ldots, w_n)$, removal ratio $\rho$, encoder $\mathcal{E}$, scorer $\mathrm{Score} \in \{\mathrm{FFT}, \mathrm{STFT}, \mathrm{LPC}, \mathrm{MI}\}$ with hyperparameters $\Theta$
\Ensure Compressed prompt $\mathbf{W}'$ of length $\lceil (1-\rho)n \rceil$
\State $\mathbf{X} \gets \mathcal{E}(\mathbf{W})$ \Comment{per-word embeddings, $\mathbb{R}^{n \times d}$}
\State $\mathbf{s} \gets \mathrm{Score}(\mathbf{X};\,\Theta)$ \Comment{Eqs.~(\ref{eq:lowpass})--(\ref{eq:mi-score})}
\For{$i = 1, \ldots, n$}
  \State $s_i \gets \infty$ if $w_i$ contains a digit, is a negation, is mid-sentence capitalised, or matches a math-context or verbal-math rule
  \State $s_i \gets 1.5\,s_i$ if sentence-initial, then $s_i \gets 2\,s_i$ if rare or adjacent to a digit
\EndFor
\State Aggregate subword scores to word level by max, then sort by score
\State $\mathcal{S} \gets$ indices of the top $\lceil (1-\rho)n \rceil$ words
\State \Return $\mathbf{W}' \gets (w_i)_{i \in \mathcal{S}}$ in original order
\end{algorithmic}
\end{algorithm}

\section{Experimental Setup}
\label{sec:setup}

\subsection{Datasets}
To cover factual questions, arithmetic word problems, and multi-hop questions, we evaluate on three public benchmarks. For factual question answering we use the first 500 examples of the SQuAD v1.1 validation split~\cite{rajpurkar2016squad}. For arithmetic word problems we use the first 500 examples of the GSM8K test split~\cite{cobbe2021gsm8k}. For multi-hop QA we use the first 500 examples of the HotpotQA distractor validation split~\cite{yang2018hotpotqa}. On SQuAD, each example provides a paragraph-length context, a question, and a short reference answer. The context is the object of compression. On GSM8K, each example is a grade-school word problem paired with a chain-of-thought solution terminating in a numeric answer. We compress the full problem-plus-solution prompt and evaluate whether the downstream LLM recovers the gold number. We are deliberate about what this measures. Because the compressed object includes the worked solution, and because the overlay of Section~\ref{sec:method-overlay} hard-protects every digit-bearing word, the gold number is almost always present in the compressed prompt by construction. The GSM8K column therefore measures whether a compressor preserves and keeps recoverable an answer that is already in the text, not whether the downstream model can reason arithmetically. The $98.0\%$ uncompressed baseline is consistent with that reading. We report it as an answer-preservation task throughout and draw no conclusions about reasoning ability. The comparison against the baseline remains fair. LLMLingua-2 is invoked with \texttt{force\_reserve\_digit=True} and so is given the same opportunity to protect numerals. On HotpotQA, each example concatenates supporting and distractor paragraphs into a single multi-document context. We compress the concatenated context and report exact match.

\subsection{Baselines}
We compare against LLMLingua-2~\cite{pan2024llmlingua2}, a state-of-the-art supervised compression method that distils a classifier from GPT-4. We use the public \path{microsoft/llmlingua-2-xlm-roberta-large-meetingbank} checkpoint through its \texttt{compress\_prompt} application programming interface (API). Following its authors' recommendation for tasks containing numeric content, we set \texttt{force\_reserve\_digit=True}. The ablation also reports two simple training-free baselines, uniform random selection and word-level term frequency-inverse document frequency (TF-IDF) ranking.

\subsection{Matched-Retention Protocol}
\label{sec:setup-protocol}
Because the two methods parameterise compression in opposite directions, one trap needs stating explicitly. TokenDSP's $\rho$ is the fraction of words \emph{removed}. LLMLingua-2's \texttt{rate} is the fraction of tokens \emph{kept}. Passing a single numeric setting to both therefore compares them at unequal retention. At a nominal setting of $0.4$, TokenDSP retains $60\%$ of the input against $40\%$ for LLMLingua-2. Every comparison in this paper is instead indexed by retention $1-\rho$, with the baseline invoked at $\texttt{rate} = 1 - \rho$, so that both methods are given the same token budget on every example. Tables~\ref{tab:main-results} and~\ref{tab:ablation} report retention as the primary axis and the corresponding TokenDSP $\rho$ in parentheses. We flag this because a same-setting comparison inflates the apparent advantage of whichever method is handed the larger budget. Any accuracy gain reported that way is an artefact of that budget.

\subsection{Downstream Model, Metrics and Hardware}
All compressed prompts are sent to \texttt{gpt-4o-mini}~\cite{hurst2024gpt4o} via the OpenAI API at temperature~0 with a short system instruction and a fixed response budget. For SQuAD and HotpotQA we report exact match (EM) after case and punctuation normalisation. For GSM8K we report the fraction of problems on which the numeric answer extracted from the reply matches the gold. We additionally record mean compression latency in milliseconds. All compression runs on a single CPU core without graphics processing unit (GPU) acceleration for both methods. The CPU-only setting deliberately tests the claim that spectral-residual scoring removes the need for GPU-scale models at the compression stage.

\section{Results and Discussion}
\label{sec:results}
This section first compares TokenDSP with the supervised baseline at matched retention (Section~\ref{sec:results-matched}). It then analyses what the spectral score selects, the cost of the capitalisation rule, and the contributions of the scorer and the overlay (Sections~\ref{sec:results-selectivity} to~\ref{sec:results-overlay}). Computational cost is examined in Section~\ref{sec:results-complexity}, and the limitations of the study are discussed in Section~\ref{sec:limitations}.

\begin{table}[!t]
\caption{End-to-end accuracy and compression latency at \emph{matched retention} on 500 SQuAD, 500 GSM8K, and 500 HotpotQA examples. Retention is the fraction of the input kept by both methods. The TokenDSP removal ratio $\rho$ is given in parentheses. The short-prompt latency column is the mean of the SQuAD and GSM8K latencies. Best accuracy per column within each retention block in bold.}
\label{tab:main-results}
\centering
\footnotesize
\setlength{\tabcolsep}{4pt}
\resizebox{\textwidth}{!}{%
\begin{tabular}{llccccc}
\toprule
\textbf{Method} & \textbf{Retention} & \textbf{SQuAD} & \textbf{GSM8K} & \textbf{HotpotQA} & \textbf{Latency} & \textbf{Latency} \\
& & EM & Accuracy & EM & short (ms) & HotpotQA (ms) \\
\midrule
Original (uncompressed) & 100\%          & 98.6\%          & 98.0\%          & 70.4\%          & n/a  & n/a \\
\midrule
TokenDSP (STFT)         & 60\% ($\rho{=}0.4$) & 93.2\%          & 82.8\%          & 64.0\%          & 25.6 & 208 \\
LLMLingua-2             & 60\%                & \textbf{93.6}\% & \textbf{83.6}\% & \textbf{65.2}\% & 393  & 852 \\
\midrule
TokenDSP (STFT)         & 40\% ($\rho{=}0.6$) & 82.2\%          & \textbf{71.2}\% & 57.2\%          & 27.2 & 207 \\
LLMLingua-2             & 40\%                & \textbf{86.2}\% & 61.6\%          & \textbf{58.6}\% & 382  & 852 \\
\bottomrule
\end{tabular}%
}
\end{table}

\subsection{Accuracy at Matched Retention}
\label{sec:results-matched}
\begin{figure}[!t]
\centering
\includegraphics[width=\textwidth]{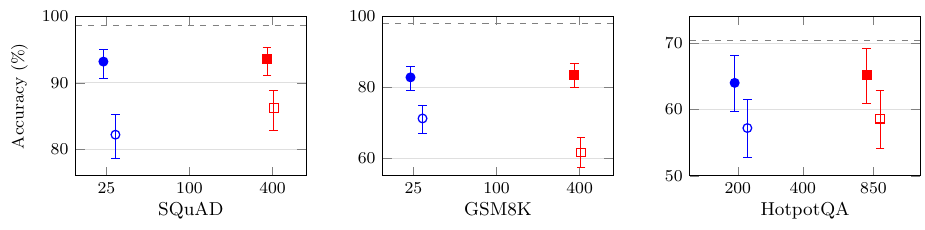}
\caption{Accuracy against compression latency (ms, log axis) at matched retention, with $95\%$ Wilson score intervals ($n = 500$ per cell). Blue circles are TokenDSP and red squares LLMLingua-2, filled for $60\%$ retention and open for $40\%$. SQuAD and GSM8K use the short-prompt mean latency of Table~\ref{tab:main-results}. Markers are offset horizontally by $\pm 7\%$ for legibility. Dashed lines mark the uncompressed prompt.}
\label{fig:tradeoff}
\end{figure}

With both methods held to the same token budget, Table~\ref{tab:main-results} reports the headline comparison at $60\%$ and $40\%$ retention. At $60\%$ retention TokenDSP trails the supervised baseline by $0.4$ points on SQuAD, $0.8$ points on GSM8K, and $1.2$ points on HotpotQA. Figure~\ref{fig:tradeoff} plots every cell against compression latency with its $95\%$ Wilson score interval, and Table~\ref{tab:ci} lists the intervals. Interval half-widths of $2$ to $4$ points bound how finely this evaluation can separate two methods. At $60\%$ retention the two methods' intervals overlap almost completely. A two-proportion $z$ test finds no significant difference on any dataset. The values are SQuAD $z = -0.25$ ($p = 0.80$), GSM8K $z = -0.34$ ($p = 0.74$), and HotpotQA $z = -0.40$ ($p = 0.69$). We therefore claim parity only in the sense that this evaluation cannot distinguish the two methods, not that they are equal. The GSM8K advantage at $40\%$ retention does separate, at $z = +3.21$ ($p = 0.0013$). The $4.0$-point SQuAD gap at $40\%$ retention does not reach significance at the $5\%$ level ($z = -1.73$, $p = 0.08$). These are unpaired tests on aggregate counts. The per-example records that a paired McNemar test needs were not stored, a gap that Section~\ref{sec:limitations} returns to. What differs by an order of magnitude is the cost of arriving there. Compression takes $25.6$\,ms against $393$\,ms on the short-prompt datasets, from an $87$\,MB encoder rather than a $2.1$\,GB supervised classifier, on one CPU core.

At the tighter $40\%$ budget, however, the picture separates by task. TokenDSP is $9.6$ points more accurate on GSM8K ($71.2$ against $61.6$), and less accurate on SQuAD and HotpotQA, by $4.0$ and $1.4$ points. The mechanism behind the GSM8K win is identifiable. The overlay hard-protects digits and math-context words. That is exactly the content a classifier trained on meeting transcripts discards when the budget is tight. Section~\ref{sec:results-overlay} quantifies how much of that win belongs to the rules rather than the transform.

\begin{table}[!t]
\caption{Accuracy (\%) with $95\%$ Wilson score intervals ($n = 500$ per cell)}
\label{tab:ci}
\centering
\small
\begin{tabular}{llcc}
\toprule
\textbf{Dataset} & \textbf{Retention} & \textbf{TokenDSP (STFT)} & \textbf{LLMLingua-2} \\
\midrule
SQuAD    & 60\% & 93.2 [90.6, 95.1] & 93.6 [91.1, 95.4] \\
GSM8K    & 60\% & 82.8 [79.2, 85.9] & 83.6 [80.1, 86.6] \\
HotpotQA & 60\% & 64.0 [59.7, 68.1] & 65.2 [60.9, 69.2] \\
\midrule
SQuAD    & 40\% & 82.2 [78.6, 85.3] & 86.2 [82.9, 88.9] \\
GSM8K    & 40\% & 71.2 [67.1, 75.0] & 61.6 [57.3, 65.8] \\
HotpotQA & 40\% & 57.2 [52.8, 61.5] & 58.6 [54.2, 62.8] \\
\bottomrule
\end{tabular}
\end{table}

\subsection{Word-Class Selectivity of the Spectral Score}
\label{sec:results-selectivity}
To test the visual-saliency analogy behind Section~\ref{sec:method-signal} directly, we measure the scorer's word-class selectivity with the overlay \emph{disabled}.

Treating non-stopwords as content words and stopwords as function words, we compute the probability that the raw STFT score ranks a randomly drawn content word above a randomly drawn function word, pooled over all 500 passages per dataset. This AUC is $0.740$ on SQuAD (over $34{,}620$ content and $17{,}364$ function tokens) and $0.726$ on GSM8K (over $23{,}872$ and $15{,}213$ tokens), against $0.5$ for chance. Mean within-passage normalised rank is $0.587$ for content words against $0.330$ for function words on SQuAD, and $0.608$ against $0.382$ on GSM8K. At $60\%$ retention, function words make up $54.3\%$ of the tokens the score discards but only $20.1\%$ of those it keeps on SQuAD. On GSM8K the corresponding shares are $57.5\%$ and $27.4\%$.

The transform therefore does systematic linguistic work without supervision, word lists, or a tagger. Because an AUC of $0.74$ is far from separable, the effect is also partial, consistent with the overlay being necessary rather than cosmetic.

\subsection{Cost of the Capitalisation Proxy}
\label{sec:results-caps}
The least principled part of the overlay is rule (iii), which protects mid-sentence capitalised words as a proper-noun proxy. Taking the in-context proper-noun tags (\texttt{NNP}/\texttt{NNPS}) of a Natural Language Toolkit (NLTK) part-of-speech tagger as an oracle, the proxy fires on $19.4\%$ of SQuAD word groups ($10{,}606$ of $54{,}800$) at a false-positive rate of $1.8\%$ ($190$ tokens). It therefore wastes $0.35\%$ of the token budget. The dominant SQuAD false positives are demonyms and sentence-initial words such as \emph{American}, \emph{The} and \emph{British}. On GSM8K the proxy fires on only $3.9\%$ of word groups ($1{,}929$ of $48{,}953$), mostly on clause-initial capitals inside chain-of-thought reasoning. Even a $27.4\%$ false-positive rate there ($529$ tokens) wastes only $1.08\%$. Because GSM8K answer tokens are numerals protected by a separate exact rule, these false positives do not threaten answer accuracy. A high-recall proxy therefore costs about one percent of the budget or less. A missed proper noun costs an answer. A part-of-speech tagger would reduce the waste, at the price of a per-call tagger pass that the training-free, low-latency premise of the method is meant to avoid.

\subsection{Cross-Dataset Ablation}
\label{sec:results-ablation}
Beyond the headline scorer, Table~\ref{tab:ablation} reports a complete $3 \times 2 \times 3$ ablation across three scoring rules (STFT, LPC, MI), two overlay states, and three datasets. Three observations are stable across the matrix.

\begin{table}[!t]
\caption{Cross-dataset $3 \times 2 \times 3$ ablation across scorers, overlay states, and datasets, at matched retention ($n = 500$ per dataset). Columns are retention. The equivalent TokenDSP $\rho$ is $1$ minus the column header. Best per column in bold.}
\label{tab:ablation}
\centering
\footnotesize
\setlength{\tabcolsep}{4pt}
\begin{tabular}{lcccccc}
\toprule
& \multicolumn{2}{c}{\textbf{GSM8K}} & \multicolumn{2}{c}{\textbf{SQuAD}} & \multicolumn{2}{c}{\textbf{HotpotQA}} \\
\cmidrule(lr){2-3} \cmidrule(lr){4-5} \cmidrule(lr){6-7}
\textbf{Configuration} & 60\% & 40\% & 60\% & 40\% & 60\% & 40\% \\
\midrule
TokenDSP (STFT) + overlay   & 82.8\%          & \textbf{71.2}\% & 93.2\%          & 82.2\%          & 64.0\%          & 57.2\%          \\
TokenDSP (LPC)  + overlay   & 83.2\%          & 70.8\%          & 93.0\%          & 82.8\%          & 64.8\%          & 57.4\%          \\
TokenDSP (MI)   + overlay   & 78.0\%          & 68.2\%          & 89.4\%          & 79.6\%          & 61.8\%          & 54.8\%          \\
TokenDSP (STFT), no overlay & 69.8\%          & 39.8\%          & 83.6\%          & 69.2\%          & 59.2\%          & 49.6\%          \\
TokenDSP (LPC),  no overlay & 67.8\%          & 44.8\%          & 82.6\%          & 68.8\%          & 60.6\%          & 50.8\%          \\
TokenDSP (MI),   no overlay & 70.0\%          & 43.4\%          & 86.8\%          & 70.2\%          & 59.6\%          & 44.6\%          \\
\midrule
Overlay only (no spectral score) & 76.4\%          & n/a             & 85.4\%          & n/a             & n/a             & n/a             \\
Random (uniform)            & 16.0\%          & 15.8\%          & 70.8\%          & 57.6\%          & 50.6\%          & 41.4\%          \\
TF-IDF (word-level)         & 10.6\%          & 10.8\%          & 66.0\%          & 48.6\%          & 48.8\%          & 36.8\%          \\
\midrule
LLMLingua-2 (supervised)    & \textbf{83.6}\% & 61.6\%          & \textbf{93.6}\% & \textbf{86.2}\% & \textbf{65.2}\% & \textbf{58.6}\% \\
\bottomrule
\end{tabular}
\end{table}

First, at $60\%$ retention, STFT and LPC with the overlay come within $1.2$ points of the supervised baseline without any configuration exceeding it. The best per dataset are $83.2$ against $83.6$ on GSM8K (LPC), $93.2$ against $93.6$ on SQuAD (STFT), and $64.8$ against $65.2$ on HotpotQA (LPC). At $40\%$ retention the picture is task-dependent. TokenDSP leads on GSM8K by $9.6$ points, and trails by $3.4$ points on SQuAD and $1.2$ points on HotpotQA.

Second, the contribution of the overlay is consistent in direction but varies with how much of the answer is numeric. On GSM8K it is worth $8$ to $15$ points at $60\%$ retention and $25$ to $31$ points at $40\%$. On SQuAD it is worth $3$ to $10$ and $9$ to $14$ points. On HotpotQA it is worth $2$ to $5$ and $7$ to $10$ points. The effect shrinks from arithmetic to factual to multi-hop QA for every scorer at $60\%$ retention and for STFT and LPC at $40\%$, the exception being MI at $40\%$ ($9.4$ points on SQuAD against $10.2$ on HotpotQA). This pattern is consistent with digit protection being the decisive rule on numeric content.

Third, with no hand-crafted rules at all, the MI scorer reaches $70.0$ on GSM8K, $86.8$ on SQuAD, and $59.6$ on HotpotQA at $60\%$ retention. That is $54.0$, $16.0$, and $9.0$ points above uniform random retention and $59.4$, $20.8$, and $10.8$ points above word-level TF-IDF. It is $13.6$, $6.8$, and $5.6$ points below LLMLingua-2. The unsupervised signal is real. Closing the remaining distance to a distilled classifier requires the overlay. ``Spectral residual'' should therefore be read as shorthand for the transform plus a short list of task-structural protection rules, not as a claim that the transform alone produces the headline accuracy.

In practice, LPC with overlay matches STFT with overlay to within $0.8$ points on every dataset at every retention. It also runs roughly $1.6\times$ faster on SQuAD (Table~\ref{tab:complexity}). That makes it the better default in a latency-bound deployment. MI is the most overlay-independent scorer, gaining only $2.6$ points from the overlay on SQuAD against $9.6$ for STFT. It is therefore the better choice when the English-specific rules cannot be used.

\subsection{Separating the Scorer from the Overlay}
\label{sec:results-overlay}
Because the second and third observations in Section~\ref{sec:results-ablation} vary one factor at a time, they cannot show how the scorer and the overlay interact. On GSM8K, where the overlay is large, a fair reading needs the fourth cell of the $2 \times 2$, which is the overlay operating with the spectral scorer removed. We implement it by assigning a uniform random base score to unprotected words and keeping the overlay intact, so that selection is driven by the rules alone. All four cells at $60\%$ retention appear in Table~\ref{tab:ablation}, as the random, overlay-only, and STFT rows.

Read together, the four cells show that both factors carry independent weight. Adding the overlay to random selection is worth $14.6$ points on SQuAD and $60.4$ points on GSM8K. Adding the spectral scorer to random selection is worth $12.8$ and $53.8$ points. Crucially, adding the spectral scorer \emph{on top of the full overlay} is still worth $7.8$ points on SQuAD ($85.4 \rightarrow 93.2$) and $6.4$ points on GSM8K ($76.4 \rightarrow 82.8$). The transform is therefore not redundant once the rules are present. The overlay in turn adds $9.6$ and $13.0$ points on top of the spectral scorer.

The interaction between the two factors is, however, strongly negative on GSM8K, where the answer tokens are numerals that the digit rule protects outright. Either factor alone therefore recovers most of what both achieve together. On SQuAD the factors are closer to additive. The general claim we support is that neither component is redundant. The claim we do not support is that the spectral score contributes equally across task types.

\subsection{Complexity and Runtime}
\label{sec:results-complexity}
Turning to cost, Table~\ref{tab:complexity} pairs each scorer's asymptotic cost with its measured per-example compression latency on a single CPU core. The overlay and aggregation steps are $\mathcal{O}(n)$ in every case. The prompts evaluated here typically have $n \le 600$ words, with $d = 384$. On SQuAD all three TokenDSP scorers run in tens of milliseconds, with LPC fastest at $14.6$\,ms, against $367$\,ms for the supervised classifier. On HotpotQA, where prompts are an order of magnitude longer, the MI scorer's $\mathcal{O}(n^3)$ Cholesky inverse dominates at $353$\,ms, against $215$\,ms for LPC and $208$\,ms for STFT. LLMLingua-2 slows to $852$\,ms. The relative advantage therefore holds on long prompts, narrowing from roughly $15\times$ to $4\times$.

\begin{table}[!t]
\caption{Asymptotic complexity and measured per-example compression latency ($n = 500$, single CPU core)}
\label{tab:complexity}
\centering
\small
\begin{tabular}{lccc}
\toprule
\textbf{Scorer} & \textbf{Complexity} & \textbf{SQuAD ms} & \textbf{HotpotQA ms} \\
\midrule
STFT          & $\mathcal{O}(n d \log W)$  & 23.9 & 207.6 \\
LPC, $p=4$    & $\mathcal{O}(n d)$         & 14.6 & 215.3 \\
MI            & $\mathcal{O}(n^2 d + n^3)$ & 23.8 & 353.5 \\
\midrule
LLMLingua-2   & supervised                 & 367  & 852   \\
\bottomrule
\end{tabular}
\end{table}

Because both compressors reduce the prompt to the same token budget, they lower the subsequent generation cost equally. The compression stage is therefore the only latency the two methods do not share. That overhead is paid on every request. It matters in high-throughput serving, CPU-only deployment, and edge settings, where the compressor sits on the critical path of every call and a $2.1$\,GB model must be resident to answer it. It matters little for a single request whose cost is mostly long-form generation. The footprint difference is more durable than the latency difference. Whether the model is $87$\,MB or $2.1$\,GB decides whether the compressor can be co-located with the application at all.

\subsection{Limitations}
\label{sec:limitations}
These results carry five limitations. The most important is that TokenDSP does not improve on supervised compression accuracy at matched retention. On five of the six dataset-retention cells in Table~\ref{tab:main-results} the supervised baseline is equal or ahead. The contribution is therefore the compute and memory saved at parity, together with one accuracy win on arithmetic word problems at a tight budget.

The retention grid is also coarse. Because only two operating points are evaluated, $60\%$ and $40\%$, the trade-off curve between and beyond them is not mapped. The crossover on GSM8K is located only to within a $20$-point interval of retention. In addition, the end-to-end evaluation covers three question-answering tasks. Long-form summarisation, dialogue transcripts and code-generation prompts are not evaluated. The scorer may behave differently on such structurally different inputs.

The protected-word overlay is a further constraint, since its negation list, capitalisation proxy and math-context dictionaries are English-specific. Porting the method to other languages would require re-deriving these lists or replacing the overlay with a language-agnostic alternative. The relative overlay independence of the MI scorer (Section~\ref{sec:results-ablation}) is the most promising starting point for that.

Finally, the reporting is thinner than it should be. Because each cell is a single deterministic run at temperature~$0$, the intervals in Table~\ref{tab:ci} capture sampling variation across examples but not run-to-run variation. Aggregate counts were stored rather than per-example outcomes, which rules out paired significance tests. The downstream model is a single LLM (\texttt{gpt-4o-mini}), and the only learned baseline is LLMLingua-2. Generalisation to other downstream models and a comparison against self-information compressors such as Selective-Context and LLMLingua are therefore not established here.

\section{Conclusion}
\label{sec:conclusion}
We presented TokenDSP, a training-free prompt-compression method that scores words by a discrete-transform property of their contextual-embedding trajectory, requiring no probe model, no task-specific training data, and no GPU at compression time. We evaluated the method end-to-end with \texttt{gpt-4o-mini} on 500 examples each from SQuAD, GSM8K, and HotpotQA, against a supervised state-of-the-art baseline on a common kept-token axis. TokenDSP reaches parity at $60\%$ retention on all three tasks, within $1.2$ points on every dataset. It compresses roughly $15\times$ faster on short prompts from an $87$\,MB encoder rather than a $2.1$\,GB classifier. At $40\%$ retention it is $9.6$ points more accurate on arithmetic word problems and less accurate on the two factual tasks. A word-class selectivity measurement shows the transform ranks content above function words at an AUC of $0.74$ with no rules active. A $2 \times 2$ decomposition shows the spectral scorer still adds $6$ to $8$ points on top of the full rule overlay. The contribution is therefore not higher accuracy than supervision, but the finding that a closed-form transform of a frozen encoder's trajectory is sufficient to match it, at an order of magnitude less compute.

\section*{Funding}
This research did not receive any specific grant from funding agencies in the public, commercial, or not-for-profit sectors.

\section*{Declaration of competing interest}
The authors declare that they have no known competing financial interests or personal relationships that could have appeared to influence the work reported in this paper.

\section*{Declaration of generative AI and AI-assisted technologies in the manuscript preparation process}
During the preparation of this work the authors used Claude (Anthropic) in order to edit the language and structure of the manuscript, to help draft parts of the Introduction, and to check the consistency of the reported numbers and references. After using this tool, the authors reviewed and edited the content as needed and take full responsibility for the content of the published article.

\section*{Data availability}
All three benchmarks are public. The evaluation code and the aggregate result files behind every reported number will be made publicly available upon acceptance.

\bibliographystyle{elsarticle-num-names}
\bibliography{references}

@inproceedings{pan2024llmlingua2,
  title     = {{LLMLingua-2}: Data Distillation for Efficient and Faithful Task-Agnostic Prompt Compression},
  author    = {Pan, Zhuoshi and Wu, Qianhui and Jiang, Huiqiang and Xia, Menglin and Luo, Xufang and Zhang, Jue and Lin, Qingwei and R{\"u}hle, Victor and Yang, Yuqing and Lin, Chin-Yew and Zhao, H. Vicky and Qiu, Lili and Zhang, Dongmei},
  booktitle = {Findings of the Association for Computational Linguistics: ACL 2024},
  year      = {2024},
  pages     = {963--981},
  doi       = {10.18653/v1/2024.findings-acl.57}
}

@inproceedings{jiang2023llmlingua,
  title     = {{LLMLingua}: Compressing Prompts for Accelerated Inference of Large Language Models},
  author    = {Jiang, Huiqiang and Wu, Qianhui and Lin, Chin-Yew and Yang, Yuqing and Qiu, Lili},
  booktitle = {Proceedings of the 2023 Conference on Empirical Methods in Natural Language Processing (EMNLP)},
  year      = {2023},
  pages     = {13358--13376},
  doi       = {10.18653/v1/2023.emnlp-main.825}
}

@inproceedings{rajpurkar2016squad,
  title     = {{SQuAD}: 100,000+ Questions for Machine Comprehension of Text},
  author    = {Rajpurkar, Pranav and Zhang, Jian and Lopyrev, Konstantin and Liang, Percy},
  booktitle = {Proceedings of the 2016 Conference on Empirical Methods in Natural Language Processing (EMNLP)},
  year      = {2016},
  pages     = {2383--2392},
  doi       = {10.18653/v1/D16-1264}
}

@article{cobbe2021gsm8k,
  title   = {Training Verifiers to Solve Math Word Problems},
  author  = {Cobbe, Karl and Kosaraju, Vineet and Bavarian, Mohammad and Chen, Mark and Jun, Heewoo and Kaiser, Lukasz and Plappert, Matthias and Tworek, Jerry and Hilton, Jacob and Nakano, Reiichiro and Hesse, Christopher and Schulman, John},
  journal = {arXiv preprint arXiv:2110.14168},
  year    = {2021}
}

@inproceedings{wang2020minilm,
  title     = {{MiniLM}: Deep Self-Attention Distillation for Task-Agnostic Compression of Pre-Trained Transformers},
  author    = {Wang, Wenhui and Wei, Furu and Dong, Li and Bao, Hangbo and Yang, Nan and Zhou, Ming},
  booktitle = {Advances in Neural Information Processing Systems 33 (NeurIPS 2020)},
  year      = {2020},
  eprint    = {2002.10957},
  archivePrefix = {arXiv}
}

@inproceedings{reimers2019sbert,
  title     = {{Sentence-BERT}: Sentence Embeddings using Siamese {BERT}-Networks},
  author    = {Reimers, Nils and Gurevych, Iryna},
  booktitle = {Proceedings of the 2019 Conference on Empirical Methods in Natural Language Processing (EMNLP)},
  year      = {2019},
  pages     = {3980--3990},
  doi       = {10.18653/v1/D19-1410}
}

@inproceedings{yang2018hotpotqa,
  title     = {{HotpotQA}: A Dataset for Diverse, Explainable Multi-hop Question Answering},
  author    = {Yang, Zhilin and Qi, Peng and Zhang, Saizheng and Bengio, Yoshua and Cohen, William W. and Salakhutdinov, Ruslan and Manning, Christopher D.},
  booktitle = {Proceedings of the 2018 Conference on Empirical Methods in Natural Language Processing (EMNLP)},
  year      = {2018},
  pages     = {2369--2380},
  doi       = {10.18653/v1/D18-1259}
}

@inproceedings{hou2007saliency,
  title     = {Saliency Detection: A Spectral Residual Approach},
  author    = {Hou, Xiaodi and Zhang, Liqing},
  booktitle = {2007 {IEEE} Conference on Computer Vision and Pattern Recognition (CVPR)},
  year      = {2007},
  doi       = {10.1109/CVPR.2007.383267}
}

@article{li2023selectivecontext,
  title   = {Unlocking Context Constraints of {LLMs}: Enhancing Context Efficiency of {LLMs} with Self-Information-Based Content Filtering},
  author  = {Li, Yucheng},
  journal = {arXiv preprint arXiv:2304.12102},
  year    = {2023}
}

@inproceedings{wang2024zerotprune,
  title     = {{Zero-TPrune}: Zero-Shot Token Pruning through Leveraging of the Attention Graph in Pre-Trained Transformers},
  author    = {Wang, Hongjie and Dedhia, Bhishma and Jha, Niraj K.},
  booktitle = {Proceedings of the IEEE/CVF Conference on Computer Vision and Pattern Recognition (CVPR)},
  year      = {2024},
  doi       = {10.1109/CVPR52733.2024.01521}
}

@article{kulesza2012dpp,
  title   = {Determinantal Point Processes for Machine Learning},
  author  = {Kulesza, Alex and Taskar, Ben},
  journal = {Foundations and Trends in Machine Learning},
  volume  = {5},
  number  = {2--3},
  pages   = {123--286},
  year    = {2012},
  doi     = {10.1561/2200000044}
}

@article{chen2023frugalgpt,
  title   = {{FrugalGPT}: How to Use Large Language Models While Reducing Cost and Improving Performance},
  author  = {Chen, Lingjiao and Zaharia, Matei and Zou, James},
  journal = {Transactions on Machine Learning Research (TMLR)},
  year    = {2024},
  eprint  = {2305.05176},
  archivePrefix = {arXiv}
}

@inproceedings{li2025promptcompressionsurvey,
  title     = {Prompt Compression for Large Language Models: A Survey},
  author    = {Li, Zongqian and Liu, Yinhong and Su, Yixuan and Collier, Nigel},
  booktitle = {Proceedings of the 2025 Conference of the North American Chapter of the Association for Computational Linguistics (NAACL)},
  year      = {2025},
  pages     = {7182--7195},
  doi       = {10.18653/v1/2025.naacl-long.368}
}

@book{oppenheim2010dsp,
  title     = {Discrete-Time Signal Processing},
  author    = {Oppenheim, Alan V. and Schafer, Ronald W.},
  edition   = {3rd},
  publisher = {Prentice Hall},
  address   = {Upper Saddle River, NJ, USA},
  year      = {2010},
  isbn      = {978-0-13-198842-2}
}

@article{mao2026partprompt,
  title   = {Parse Trees Guided {LLM} Prompt Compression},
  author  = {Mao, Wenhao and Hou, Chengbin and Zhang, Tianyu and Lin, Xinyu and Tang, Ke and Lv, Hairong},
  journal = {IEEE Transactions on Pattern Analysis and Machine Intelligence},
  volume  = {48},
  number  = {1},
  pages   = {421--435},
  year    = {2026},
  doi     = {10.1109/TPAMI.2025.3609956}
}

@article{wang2025ltm,
  title   = {Efficient Visual Transformer by Learnable Token Merging},
  author  = {Wang, Yancheng and Yang, Yingzhen},
  journal = {IEEE Transactions on Pattern Analysis and Machine Intelligence},
  volume  = {47},
  number  = {11},
  pages   = {9597--9608},
  year    = {2025},
  doi     = {10.1109/TPAMI.2025.3588186}
}

@article{chang2024speechprompt,
  title   = {{SpeechPrompt}: Prompting Speech Language Models for Speech Processing Tasks},
  author  = {Chang, Kai-Wei and Wu, Haibin and Wang, Yu-Kai and Wu, Yuan-Kuei and Shen, Hua and Tseng, Wei-Cheng and Kang, Iu-thing and Li, Shang-Wen and Lee, Hung-Yi},
  journal = {IEEE/ACM Transactions on Audio, Speech, and Language Processing},
  volume  = {32},
  pages   = {3730--3744},
  year    = {2024},
  doi     = {10.1109/TASLP.2024.3436618}
}

@article{zheng2024blackbox,
  title   = {Black-Box Prompt Tuning With Subspace Learning},
  author  = {Zheng, Yuanhang and Tan, Zhixing and Li, Peng and Liu, Yang},
  journal = {IEEE/ACM Transactions on Audio, Speech, and Language Processing},
  volume  = {32},
  pages   = {3002--3013},
  year    = {2024},
  doi     = {10.1109/TASLP.2024.3407519}
}

@article{zuo2024fdrnet,
  title   = {Image Super-Resolution via Efficient Transformer Embedding Frequency Decomposition With Restart},
  author  = {Zuo, Yifan and Yao, Wenhao and Hu, Yuqi and Fang, Yuming and Liu, Wei and Peng, Yuxin},
  journal = {IEEE Transactions on Image Processing},
  volume  = {33},
  pages   = {4670--4685},
  year    = {2024},
  doi     = {10.1109/TIP.2024.3444317}
}

@article{zeng2024tcformer,
  title   = {{TCFormer}: Visual Recognition via Token Clustering Transformer},
  author  = {Zeng, Wang and Jin, Sheng and Xu, Lumin and Liu, Wentao and Qian, Chen and Ouyang, Wanli and Luo, Ping and Wang, Xiaogang},
  journal = {IEEE Transactions on Pattern Analysis and Machine Intelligence},
  volume  = {46},
  number  = {12},
  pages   = {9521--9535},
  year    = {2024},
  doi     = {10.1109/TPAMI.2024.3425768}
}

@book{wold1938decomposition,
  title     = {A Study in the Analysis of Stationary Time Series},
  author    = {Wold, Herman},
  publisher = {Almqvist and Wiksell},
  address   = {Stockholm},
  year      = {1938}
}

@book{rasmussen2006gp,
  title     = {Gaussian Processes for Machine Learning},
  author    = {Rasmussen, Carl E. and Williams, Christopher K. I.},
  publisher = {MIT Press},
  address   = {Cambridge, MA, USA},
  year      = {2006},
  isbn      = {978-0-262-18253-9}
}

@inproceedings{krause2005nearoptimal,
  title     = {Near-Optimal Nonmyopic Value of Information in Graphical Models},
  author    = {Krause, Andreas and Guestrin, Carlos},
  booktitle = {Proceedings of the 21st Conference on Uncertainty in Artificial Intelligence (UAI)},
  pages     = {324--331},
  year      = {2005},
  eprint    = {1207.1394},
  archivePrefix = {arXiv}
}

@inproceedings{bolya2023tome,
  title     = {Token Merging: Your {ViT} but Faster},
  author    = {Bolya, Daniel and Fu, Cheng-Yang and Dai, Xiaoliang and Zhang, Peizhao and Feichtenhofer, Christoph and Hoffman, Judy},
  booktitle = {International Conference on Learning Representations (ICLR)},
  year      = {2023},
  eprint    = {2210.09461},
  archivePrefix = {arXiv}
}

@inproceedings{tang2025perception,
  title     = {Perception Compressor: A Training-Free Prompt Compression Framework in Long Context Scenarios},
  author    = {Tang, Jiwei and Xu, Jin and Lu, Tingwei and Zhang, Zhicheng and Zhao, Yiming and Hai, Lin and Zheng, Hai-Tao},
  booktitle = {Findings of the Association for Computational Linguistics: NAACL 2025},
  pages     = {4093--4108},
  year      = {2025},
  doi       = {10.18653/v1/2025.findings-naacl.229}
}

@article{hu2026beaver,
  title   = {{BEAVER}: A Training-Free Hierarchical Prompt Compression Method via Structure-Aware Page Selection},
  author  = {Hu, Zhengpei and Li, Kai and Fu, Dapeng and Zeng, Chang and Li, Yue and Tang, Yuanhao and Huang, Jianqiang},
  journal = {arXiv preprint arXiv:2603.19635},
  year    = {2026}
}

@inproceedings{tang2026comi,
  title     = {{COMI}: Coarse-to-fine Context Compression via Marginal Information Gain},
  author    = {Tang, Jiwei and Liu, Shilei and Zhang, Zhicheng and Yuan, Yujin and Zheng, Libin and Su, Wenbo and Zheng, Bo},
  booktitle = {International Conference on Learning Representations (ICLR)},
  year      = {2026},
  eprint    = {2602.01719},
  archivePrefix = {arXiv}
}

@inproceedings{liskavets2025cpc,
  title     = {Prompt Compression with Context-Aware Sentence Encoding for Fast and Improved {LLM} Inference},
  author    = {Liskavets, Barys and Ushakov, Maxim and Roy, Shuvendu and Klibanov, Mark and Etemad, Ali and Luke, Shane K.},
  booktitle = {Proceedings of the AAAI Conference on Artificial Intelligence},
  pages     = {24595--24604},
  year      = {2025},
  doi       = {10.1609/aaai.v39i23.34639}
}

@article{hurst2024gpt4o,
  title   = {{GPT-4o} System Card},
  author  = {Hurst, Aaron and Lerer, Adam and Goucher, Adam P. and Perelman, Adam and Ramesh, Aditya and Clark, Aidan and others},
  journal = {arXiv preprint arXiv:2410.21276},
  year    = {2024}
}

@inproceedings{kummer2026promptcompressionwildmeasuring,
  title     = {Prompt Compression in the Wild: Measuring Latency, Rate Adherence, and Quality for Faster {LLM} Inference},
  author    = {Kummer, Cornelius and Jurkschat, Lena and F{\"a}rber, Michael and Vahdati, Sahar},
  editor    = {Campos, Ricardo and others},
  booktitle = {Advances in Information Retrieval (ECIR 2026)},
  series    = {LNCS},
  volume    = {16483},
  pages     = {257--271},
  publisher = {Springer},
  address   = {Cham},
  year      = {2026},
  doi       = {10.1007/978-3-032-21289-4_17}
}

@inproceedings{guestrin2005sensor,
  title     = {Near-Optimal Sensor Placements in {G}aussian Processes},
  author    = {Guestrin, Carlos and Krause, Andreas and Singh, Ajit Paul},
  booktitle = {Proceedings of the 22nd International Conference on Machine Learning (ICML)},
  pages     = {265--272},
  publisher = {ACM},
  address   = {New York, NY, USA},
  year      = {2005},
  doi       = {10.1145/1102351.1102385}
}

\end{document}